\documentclass[10pt,twocolumn,letterpaper]{article}

\usepackage{cvpr}              
\definecolor{cvprblue}{rgb}{0.21,0.49,0.74}
\usepackage[pagebackref,breaklinks,colorlinks,allcolors=cvprblue]{hyperref}

\def\confName{CVPR}
\def\confYear{2027}

\usepackage{amsmath,amssymb}
\usepackage{url}
\usepackage{enumitem}
\usepackage{graphicx}
\usepackage{booktabs}
\usepackage{multirow}
\usepackage{wrapfig}

\title{HandVista: Scaling and Diversifying 3D Hand Pose Data through Rendering-Conditioned Image Generation}

\author{Jinglei Zhang$^1$\quad Bingde Liu$^1$\quad Yang Zhou$^2$\quad Kaijing Ma$^2$\quad \\
Dingning Liu$^2$\quad Ronghao Dang\quad Chao Ma$^{1,}$$^{\dag}$ \\
 $^1$Shanghai Jiao Tong University\quad $^2$Fudan University\\
{\tt\small \{{zhangjinglei168, chaoma}\}@sjtu.edu.cn}
}

\begin{document}
\maketitle
\footnotetext{$^{\dag}$Corresponding author.}
\begin{abstract}
The performance and generalization of monocular 3D hand pose estimation remain constrained by the limited scale and diversity of existing training data. Although graphics-based synthesis provides accurate geometric annotations, conventional rendering pipelines typically rely on limited HDR backgrounds, predominantly adopt centered-hand configurations and render only hands or hands with arms, restricting both visual and perspective diversity. We introduce HandVista, a large-scale synthetic hand dataset with substantial diversity in hand poses, backgrounds, hand--object interactions, hand locations, camera configurations and body settings. We construct the dataset through a geometry-preserving rendering-and-generation pipeline. Starting from hand poses obtained from existing datasets and generative pose models, we render textured meshes under diverse virtual camera settings. Our pipeline incorporates full-body rendering to capture realistic self-occlusion and body backgrounds. Guided by structured prompts, a large image-generation model transforms these renderings into photorealistic images with diverse appearances while preserving the underlying hand geometry. We further preserve geometric fidelity through rendering-based appearance control, geometry-constrained prompting, and geometry-consistency filtering. The resulting dataset comprises approximately 9.3 million images spanning isolated hands, hand--object interactions, third-person views, and egocentric scenarios, with accurate MANO, keypoint, mesh, and camera annotations. We further improve WiLoR by introducing camera-conditioned inputs and full-image perspective projection with the actual camera intrinsics. Experiments show consistent performance gains across benchmarks as the scale of HandVista increases. Trained with the full HandVista dataset, the model achieves state-of-the-art performance on both FreiHAND and HO-3D. Code, model and dataset: \href{https://thundervvv.github.io/HandVista}{https://thundervvv.github.io/HandVista}.
\end{abstract}    
\section{Introduction}
\label{sec:intro}

Recovering 3D hand poses from monocular images has recently attracted considerable attention because of its crucial role in providing useful action signals for pre-training embodied models, such as Vision-Language-Action (VLA) models~\cite{zheng2026egoscale,li2025scalable} and World Action Models (WAM)~\cite{dyna2026dyna2,agarwal2026cosmos}. Despite remarkable progress in monocular 3D hand pose estimation, existing training datasets~\cite{banerjee2025hot3d, fan2023arctic, chao2021dexycb, zimmermann2019freihand, hampali2020ho3d} are still largely collected under controlled or instrumented settings. Consequently, these datasets typically provide limited scene diversity and pose diversity, while their collection processes remain costly and difficult to scale. Such limitations in training data constrain the capabilities of existing hand pose estimation models, hindering their generalization to a broader range of scenes and hand poses.

\begin{figure*}[t]
  \centering
  \includegraphics[width=\textwidth]{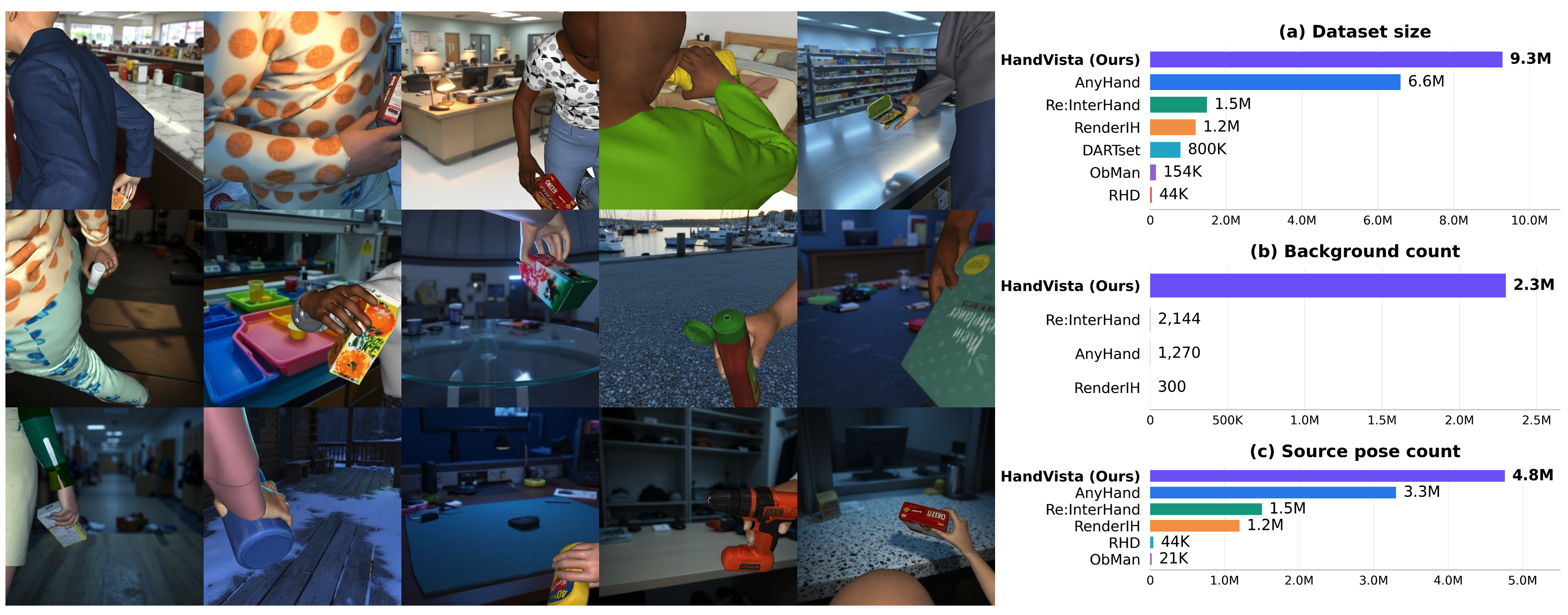}
  \caption{\textbf{Overview of HandVista.} Our dataset provides large-scale and geometrically accurate hand images with diverse hand locations, camera perspectives, appearances, and scenes.}
  \label{fig:teaser}
  \vspace{-0.5cm}
\end{figure*}

Several recent studies~\cite{si2026anyhand, zhao2025analyzing, moon2023re-interhand} have sought to scale up hand pose estimation datasets through rendering-based image synthesis. A representative method, AnyHand~\cite{si2026anyhand}, uses a rendering engine to render textured hand meshes from parametric hand models and composite them with background images, thereby producing synthetic data with accurate hand pose annotations. Such synthesis-based approaches show considerable potential because they enable datasets to be constructed at scale. Nevertheless, they suffer from three major limitations. First, their reliance on conventional rendering pipelines with a limited set of HDR backgrounds restricts the visual diversity of the synthesized images. Second, they typically adopt a fixed rendering configuration in which the hand is centered in the image without varying perspective effects depending on hand positions. Third, they typically render only hands or arms, omitting the rest of the body as background context and failing to capture self-occlusions involving other body parts. Inspired by the remarkable capabilities of recent large-scale image generation models~\cite{openai2026gptimage2, google2025nanobananapro, chen2026boogu}, we propose a hybrid rendering-and-generation approach that combines the precise pose controllability of graphics-based rendering with the photorealistic synthesis capabilities of large generative models. This approach aims to improve the visual diversity of synthetic training data for enhancing the performance of hand pose estimation models.

In this work, we introduce HandVista, a large-scale synthetic dataset for hand pose estimation that features high visual diversity and substantial diversity in hand locations and perspective effects. 
First, we develop a scalable hybrid synthesis framework that integrates graphics-based rendering with image generation models, scaling visual diversity while preserving geometric fidelity. Leveraging advanced large-scale image generation models, we scale environmental and photographic diversity through billion-scale compositional text prompting. To preserve geometric fidelity, we introduce multiple geometry-stable strategies, including geometry-stable appearance diversification via rendering, geometry-constrained hand--object prompting, and geometry-consistency filtering. 
Second, unlike existing methods that predominantly synthesize hands at the image center, we introduce perspective-diverse rendering that explicitly varies hand locations, camera focal lengths, scales, and truncations. 
Third, for a subset of the data, we integrate hand meshes with clothed human body assets for rendering and generation.
Finally, building on the state-of-the-art model of WiLoR~\cite{potamias2024wilor}, we develop WiLoR$^\dagger$ by introducing camera-conditioned inputs and projection with the actual camera intrinsics. We conduct extensive data ablations under mixed training with HandVista and existing datasets, demonstrating the effectiveness of HandVista for improving hand pose reconstruction.

By combining existing training datasets with HandVista synthetic data, WiLoR$^\dagger$ achieves state-of-the-art performance on both FreiHAND~\cite{zimmermann2019freihand} and HO-3D~\cite{hampali2020ho3d}, outperforming both the original WiLoR and its AnyHand-augmented counterpart. Compared with the original WiLoR, PA-MPJPE is reduced from 5.50 to 5.36 mm on FreiHAND and from 7.50 to 7.27 mm on HO-3D. Ablation studies across different dataset scales further show consistent gains as the amount of synthetic data increases, confirming the scalability and effectiveness of HandVista.

In summary, we introduce HandVista, a large-scale synthetic dataset designed to improve the performance of 3D hand pose estimation models. Our main contributions are threefold:

\begin{itemize}[
    noitemsep,
    topsep=0pt,
    leftmargin=*,
    labelsep=0.5em
]
\item We propose a scalable hybrid synthesis framework that integrates graphics-based rendering with large-scale image generation models, combining accurate geometric control with diverse visual synthesis. Our framework further introduces perspective-diverse rendering by explicitly varying hand locations and camera focal lengths, and incorporates full-body rendering.

\item We build WiLoR$^\dagger$ upon the state-of-the-art WiLoR by introducing camera-conditioned inputs and projection with the actual camera intrinsics. Based on WiLoR$^\dagger$, we conduct extensive data ablations to validate the effectiveness of HandVista.

\item WiLoR$^\dagger$ trained with HandVista establishes new state-of-the-art performance across multiple benchmarks.
\end{itemize}

\section{Related Work}

\begin{table*}[t]
\centering
\caption{\textbf{Comparison with representative synthetic hand-pose datasets.}
``Render+Gen.'' denotes graphics rendering followed by geometry-preserving image generation. ``--'' means that it is not emphasized as such in the original dataset. }
\vspace{-0.3cm}
\label{tab:synthetic_dataset_comparison}
\scriptsize
\resizebox{\textwidth}{!}{%
\begin{tabular}{@{}lclllccc@{}}
\toprule
\textbf{Dataset} & \textbf{Size} & \textbf{Appearance pipeline} & \textbf{Background} & \textbf{Hand setting} & \textbf{Object} & \textbf{Focal diversity} & \textbf{Position / truncation} \\
\midrule
RHD~\cite{zimmermann2017rhd} & 44K & Rendering & Static & Single hand & -- & -- & -- \\
ObMan~\cite{hasson2019obman} & 154K & Rendering & Static & Hand--object & $\checkmark$ & -- & -- \\
DARTset~\cite{gao2022dartset} & 800K & Rendering & Static & Single hand & -- & -- & -- \\
Re:InterHand~\cite{moon2023re-interhand} & 1.5M & Rendering & HDR indoor & Two hands & -- & -- & -- \\
RenderIH~\cite{li2023renderih} & 1.2M & Rendering & HDR indoor/outdoor & Two hands & -- & -- & -- \\
HandSynthesis~\cite{zhao2025analyzing} & 460K & Rendering & HDR indoor/outdoor & Single / hand--object & $\checkmark$ & -- & -- \\
AnyHand~\cite{si2026anyhand} & 6.6M & Rendering & HDR indoor/outdoor & Single / hand--object & $\checkmark$ & $\checkmark$ & -- \\
\midrule
\textbf{HandVista (Ours)} & \textbf{9.3M} & \textbf{Render+Gen.} & \textbf{Generated, diverse} & \textbf{Single / hand--object} & $\checkmark$ & $\checkmark$ & $\checkmark$ \\
\bottomrule
\end{tabular}%
}
\vspace{-0.2cm}
\end{table*}

\noindent \textbf{Monocular 3D Hand Reconstruction.}
Early 3D hand pose estimation evolved from depth-based methods~\cite{ge2016robust, kyriazis2011efficient, tagliasacchi2015robust} to monocular RGB reconstruction that directly regresses 3D hand parameters~\cite{boukhayma20193d,romero2022embodied}. Subsequent works explored heatmap supervision and iterative refinement~\cite{zhang2019end,baek2019pushing}, direct mesh regression~\cite{kulon2019single,kulon2020weakly}, and robustness to occlusion and motion blur~\cite{park2022handoccnet,oh2023recovering}. More recently, HaMeR~\cite{pavlakos2024hamer} shows strong generalization by scaling model capacity and heterogeneous training data, Hamba~\cite{dong2024hamba} models spatial dependencies over the hand mesh, and WiLoR~\cite{potamias2024wilor} combines efficient hand localization with mesh-aligned refinement. Our work complements these model advances by scaling geometrically accurate training data, deliberately diversifying its cameras and layouts, and adapting a WiLoR-style estimator to exploit the benefit of data.

\noindent \textbf{Synthetic Data for Hand Pose Estimation.}
Synthetic data provides exact 3D labels without costly capture and annotation. RHD~\cite{zimmermann2017rhd} established rendered supervision for single-hand estimation, while ObMan~\cite{hasson2019obman} jointly rendered hands and objects to model interaction and occlusion. DARTset~\cite{gao2022dartset} increased appearance diversity through textures and accessories. For interacting hands, Re:InterHand~\cite{moon2023re-interhand} relights captured geometry, while RenderIH~\cite{li2023renderih} scales interacting-hand data through pose optimization and rendering. HandSynthesis~\cite{zhao2025analyzing} analyzes factors affecting synthetic-to-real transfer, and AnyHand~\cite{si2026anyhand} further scales simulation-native data to millions of single-hand and hand--object samples. Despite this progress, these datasets remain primarily based on conventional rendering or compositing, whose image statistics may differ from unconstrained photographs. Moreover, focal length, off-center placement, hand scale, and boundary truncation are rarely modeled jointly as explicit dimensions of dataset diversity (Tab.~\ref{tab:synthetic_dataset_comparison}).

\noindent \textbf{Generative Hand Image Synthesis.}
Generative models offer another route to realism by translating geometric controls into natural images. GANerated Hands~\cite{mueller2018ganerated} pioneered image-to-image translation from rendered hands to realistic appearances. More recent diffusion-based methods improve controllability and diversity: HandBooster~\cite{xu2024handbooster} synthesizes challenging hand--object examples, HOIDiffusion~\cite{zhang2024hoidiffusion} disentangles 3D interaction structure from appearance, and AttentionHand~\cite{park2024attentionhand} conditions generation on geometric and textual cues. FoundHand~\cite{chen2025foundhand} trains a hand-specific diffusion model at large scale, while SesaHand~\cite{zhao2026sesahand} improves semantic and structural alignment for 3D reconstruction. Unlike these works, which mainly focus on generative models themselves, HandVista targets large-scale dataset construction while leveraging off-the-shelf advanced large image generation models.
\section{Method}
\label{sec:method}

\begin{figure*}[t]
  \centering
  \includegraphics[width=0.9\textwidth]{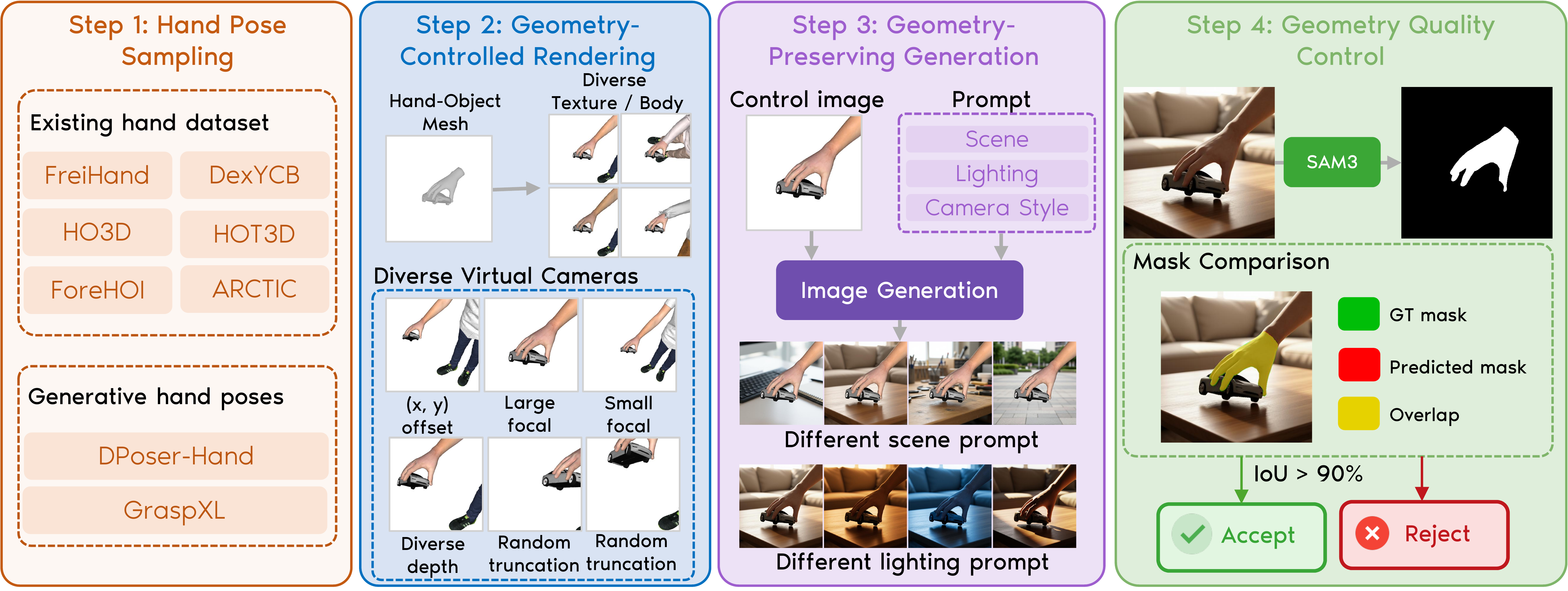}
  \vspace{-0.3cm}
  \caption{\textbf{Overview of the HandVista synthesis pipeline.}
  Starting from diverse pose sources, we first perform geometry-controlled rendering with diverse textures and cameras. The rendered control image is then combined with structured prompts to generate diverse images. Finally, a geometry quality-control module filters out samples that fail geometric consistency.}
  \label{fig:method}
  \vspace{-0.3cm}
\end{figure*}

\subsection{Overview}

Our goal is to construct a large-scale synthetic training set that simultaneously provides broad visual diversity and accurate 3D hand geometry. HandVista is built around three key principles. First, we explicitly model \textbf{perspective diversity} by varying hand location, focal length, scale, and truncation during rendering, rather than restricting hands to the image center. Second, we \textbf{decouple geometry from appearance}: a graphics renderer determines the hand pose, hand--object configuration, camera geometry, and foreground appearance, while a large image-generation model is used to diversify the surrounding scene, illumination, and photographic appearance. Third, we enforce \textbf{geometry-preserving generation} by constraining the rendered foreground during image synthesis and filtering generated images that deviate from the reference geometry. In essence, HandVista explicitly controls what must remain geometrically correct while aggressively scaling what can vary in appearance.

As illustrated in Fig.~\ref{fig:method}, HandVista integrates diverse pose sources covering isolated hands and hand--object interactions, drawn from existing datasets including FreiHAND~\cite{zimmermann2019freihand}, HO-3D~\cite{hampali2020ho3d}, DexYCB~\cite{chao2021dexycb}, ARCTIC~\cite{fan2023arctic}, HOT3D~\cite{banerjee2025hot3d}, and ForeHOI~\cite{chen2026forehoi}, as well as generative pose models including GraspXL~\cite{zhang2024graspxl} and DPoser-Hand~\cite{lu2025dposer}. The detailed composition and numbers are provided in Appendix. Given MANO pose and shape parameters $\boldsymbol{\theta}$ and $\boldsymbol{\beta}$, and camera intrinsics $\mathbf{K}$, the rendering stage produces a geometrically accurate control image together with consistent geometric supervision. When an object mesh is available, its camera-space geometry is rendered jointly with the hand to preserve contact and occlusion relationships. The generation stage then transforms the rendered control into a realistic image while preserving the foreground geometry, followed by geometry-aware quality control. This pipeline produces approximately 9.3 million synthetic images in total.

\subsection{Perspective-Diverse Controlled Rendering}
\label{sec:rendering}

\begin{figure}[t]
  \centering
  \vspace{-8pt}
  \includegraphics[width=0.9\linewidth]{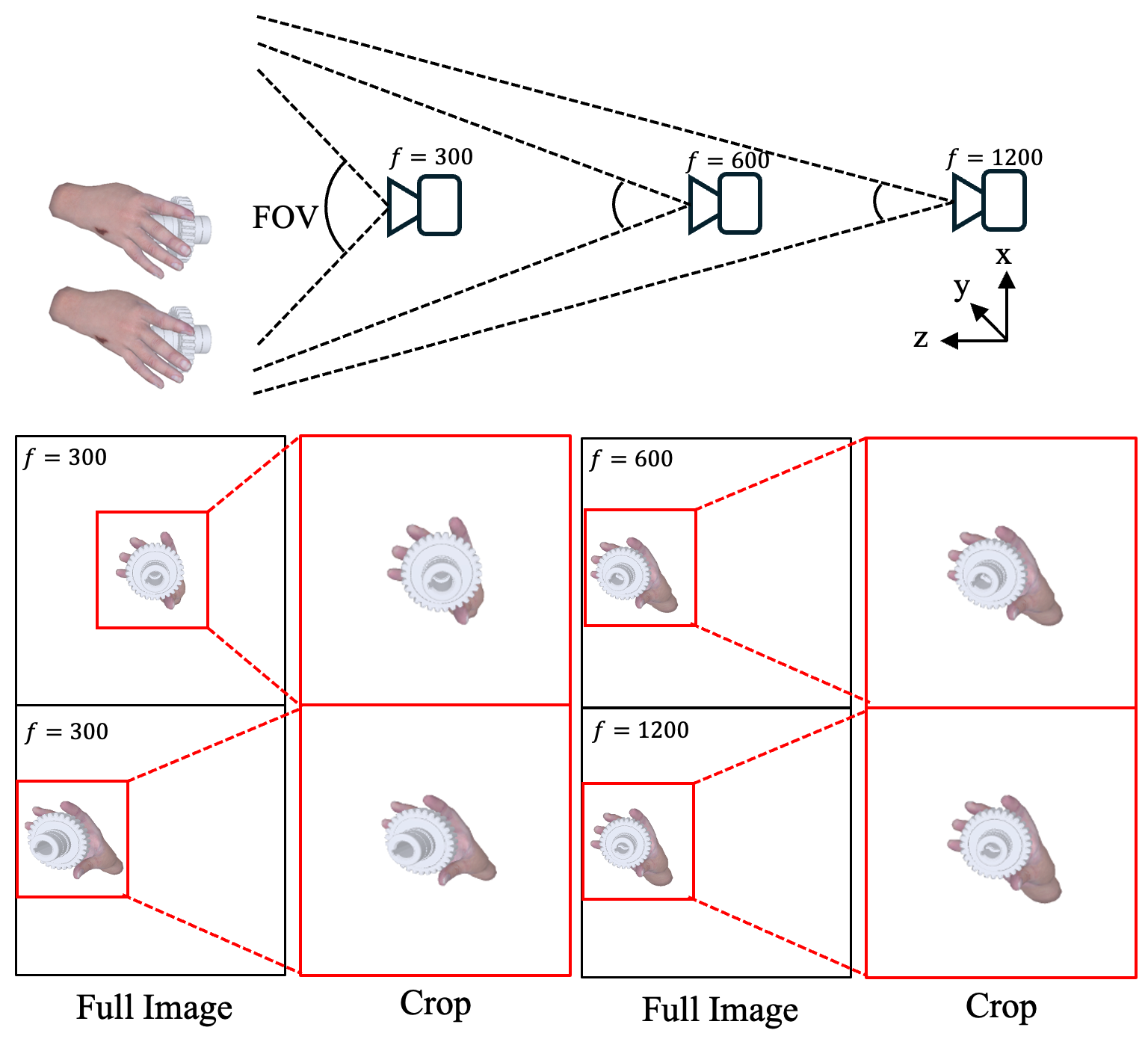}
  \caption{\textbf{Perspective differences between centered and off-center hands.}}
  \label{fig:position}
  \vspace{-0.5cm}
\end{figure}

\paragraph{Perspective differences beyond centered-hand rendering.} Existing synthetic pipelines often render a hand at the fixed image center, such as AnyHand \cite{si2026anyhand}. Although methods such as HaMeR and WiLoR operate on cropped hand images, this does not mean that synthetic training data only need to render hands at the image center. Due to perspective projection, hands located at different positions in the original image can exhibit noticeably different appearances after cropping, even when they share exactly the same underlying 3D hand MANO parameters. This effect becomes particularly pronounced under short focal lengths.
As illustrated in Fig.~\ref{fig:position}, we render the same hand configuration at the image center and near the image boundary using a focal length of 300. Specifically, we keep the MANO pose parameters and global hand rotation identical, and vary only the horizontal hand position in the image. Despite having identical MANO parameters, the resulting hand crops exhibit clear perspective-induced differences. This observation highlights the importance of explicitly diversifying hand locations during synthetic data generation, rather than restricting rendered hands to the image center.

\paragraph{Perspective-diverse camera sampling.}
Motivated by the above findings on perspective effects, we render each sampled pose with varying hand positions and camera focal lengths. Let $W$ and $H$ be the image width and height, $L$ the spatial extent of the hand mesh, $f$ the sampled focal length, and $r$ the target hand size as a fraction of $\min(W,H)$. We sample $f$ log-uniformly and $r$ uniformly, and choose the hand depth as
\begin{equation}
    z = \operatorname{clip}\left(\frac{fL}{r\min(W,H)}, z_{\min}, z_{\max}\right).
    \label{eq:camera_depth}
\end{equation}
This construction approximately preserves the requested image-space hand size while allowing focal length and depth to vary independently. We then sample a target image location and solve for an $x$--$y$ translation that projects the hand centroid to that location. The admissible range is defined using the projected hand bounding box rather than the image dimensions, which enables both fully visible hands and controlled truncation near image boundaries. Samples with invalid depth or insufficient visible hand vertices are resampled. In our implementation, $f\in[300,1200]$ pixels, $r\in[0.2,0.7]$, and $z\in[0.2,3.0]$ meters; up to half of the projected bounding box may extend beyond an image boundary, while at least $35\%$ of hand vertices must remain visible. The final intrinsic matrix is
stored with the generated sample. This process substantially broadens the distributions of image location, truncation, apparent scale, perspective distortion, and focal length while retaining exact 3D labels.

\paragraph{Geometry-stable appearance diversification via rendering.}
To diversify hand appearance, we compare two alternatives: relying on text prompts to control hand texture during image generation or introducing texture variation during rendering. We find that the former leads to a higher probability of geometric instability in the experiments, as shown in Fig.~\ref{fig:texture_control}. We therefore adopt the latter and use the DART~\cite{gao2022dart} hand texture library to provide diverse hand textures while preserving geometric consistency. The texture pool contains 284 complete UV atlases: 270 skin textures, covering three skin-tone groups and five appearance categories (plain skin, moles, nail variations, scars, and tattoos), together with 14 glove textures. Following DART, we extend MANO with a short wrist mesh. For each sample, we randomly select a hand texture from this pool and render the textured hand mesh as the RGB control image. For hand-object interaction samples, the object mesh and its texture are rendered jointly with the hand to preserve occlusion and contact cues. We additionally render a binary reference mask of the visible hand region, which is later used for quality-control filtering in the image generation stage.

\paragraph{Full-body rendering.}
In addition to hand-only rendering with DART textures, we incorporate full-body rendering for a subset of the data. We use selected full-body assets from BEDLAM2~\cite{tesch2026bedlam2} that feature diverse body poses, textures, and clothing. Given a target hand pose, we randomly sample a full-body pose from BEDLAM2. We then rotate and translate the hand mesh to align its wrist with the corresponding wrist joint of the sampled body, thereby attaching the hand to the full-body asset.

\begin{table*}[t]
\centering
\caption{\textbf{Comparison with the state of the art on FreiHAND.}
PA-MPJPE and PA-MPVPE are reported in mm. Best and second-best results are highlighted in bold and underlined, respectively.}
\vspace{-0.3cm}
\label{tab:freihand_results}
\small
\begin{tabular}{@{}lcccc@{}}
\toprule
\textbf{Method} & \textbf{PA-MPJPE} $\downarrow$ & \textbf{PA-MPVPE} $\downarrow$ & \textbf{F@5} $\uparrow$ & \textbf{F@15} $\uparrow$ \\
\midrule
AMVUR~\cite{jiang2023probabilistic} & 6.20 & 6.10 & 0.767 & 0.987 \\
HaMeR~\cite{pavlakos2024hamer} & 6.00 & 5.70 & 0.785 & 0.990 \\
Hamba~\cite{dong2024hamba} & 5.70 & 5.30 & 0.806 & 0.992 \\
WiLoR~\cite{potamias2024wilor} & 5.50 & 5.10 & 0.825 & \underline{0.993} \\
AnyHand-WiLoR~\cite{si2026anyhand} & \underline{5.39} & \underline{5.05} & \underline{0.827} & \textbf{0.994} \\
\midrule
\textbf{WiLoR$^\dagger$ w/ HandVista (Ours)} & \textbf{5.36} & \textbf{5.01} & \textbf{0.828} & \textbf{0.994} \\
\bottomrule
\end{tabular}
\vspace{-0.3cm}
\end{table*}

\begin{table*}[t]
\centering
\caption{\textbf{Comparison with the state-of-the-art on HO-3D v2.}
PA-MPJPE and PA-MPVPE are reported in mm. Best and second-best results are highlighted in bold and underlined, respectively.}
\vspace{-0.3cm}
\label{tab:ho3d_results}
\begin{tabular}{@{}lcccccc@{}}
\toprule
\textbf{Method} & \textbf{AUC$_\mathrm{J}$} $\uparrow$ & \textbf{PA-MPJPE} $\downarrow$ & \textbf{AUC$_\mathrm{V}$} $\uparrow$ & \textbf{PA-MPVPE} $\downarrow$ & \textbf{F@5} $\uparrow$ & \textbf{F@15} $\uparrow$ \\
\midrule
AMVUR~\cite{jiang2023probabilistic} & 0.835 & 8.30 & 0.836 & 8.20 & 0.608 & 0.965 \\
HaMeR~\cite{pavlakos2024hamer} & 0.846 & 7.70 & 0.841 & 7.90 & 0.635 & 0.980 \\
Hamba~\cite{dong2024hamba} & 0.850 &  7.50 &  0.843 & 7.70 &  0.648 & 0.982 \\
WiLoR~\cite{potamias2024wilor} & 0.851 & 7.50 & 0.846 & 7.70 & 0.646 & \underline{0.983} \\
AnyHand-WiLoR~\cite{si2026anyhand} & \underline{0.853} & \underline{7.36} & \underline{0.848} & \underline{7.62} & \underline{0.649} & \textbf{0.984} \\
\midrule
\textbf{WiLoR$^\dagger$ w/ HandVista (Ours)} & \textbf{0.855}	& \textbf{7.27}	& \textbf{0.849}	& \textbf{7.53}	& \textbf{0.663}	& \underline{0.983} \\
\bottomrule
\end{tabular}%
\vspace{-0.3cm}
\end{table*}

\subsection{Scalable Geometry-Preserving Generation}
\label{sec:generation}

Given the rendered control image $\mathbf{C}$, an image-generation model synthesizes
\begin{equation}
    \tilde{\mathbf{I}}=G(\mathbf{C},\mathbf{P};\boldsymbol{\epsilon}),
    \label{eq:generation}
\end{equation}
where $\mathbf{P}$ is a structured text instruction and $\boldsymbol{\epsilon}$ controls stochastic variation. The instruction explicitly treats the rendered hand geometry as a hard constraint: the generator may change background, illumination, shadows, and image-capture style, but must preserve hand parts. 

\paragraph{Scalable generation with low cost and latency.}
We compare GPT-Image-2~\cite{openai2026gptimage2}, Nano Banana Pro~\cite{google2025nanobananapro}, and the open-source SOTA model Boogu-Image~\cite{chen2026boogu} as candidate generators. While GPT-Image-2 and Nano Banana Pro deliver strong visual quality, their high inference cost and generation latency make million-scale synthesis impractical. We therefore adopt Boogu-Image, which provides substantially higher throughput at much lower cost. Importantly, our renderer-guided pipeline explicitly constrains hand geometry, hand-object interactions, and foreground appearance, thereby reducing the burden on the image generator. Under this structured synthesis framework, Boogu-Image achieves generation quality close to GPT-Image-2 while enabling efficient large-scale data generation.

\paragraph{Billion-scale structured prompt combinations.}
Previous rendering-only synthetic pipelines are limited by the size and diversity of manually prepared scene assets. In contrast, our rendering-generation framework can leverage diverse text prompts to synthesize a substantially broader range of scenes, illumination conditions, and photographic effects, enabling scalable appearance diversification beyond a fixed asset library. We construct each generation instruction by sampling from a structured, factorized prompt space rather than maintaining a fixed list of complete prompts:
\begin{itemize}[leftmargin=*,noitemsep,topsep=2pt]
    \item \textbf{Scene and surface.} We define 300 places from 21 semantic categories, including home, office, retail, transportation, outdoor, industrial, medical, sports, and entertainment environments. Each place is paired only with category-compatible surfaces. The 55 material or ground types produce approximately 3.0K valid place--surface pairs.
    \item \textbf{Background attributes.} We sample four levels of background complexity, four depth-of-field settings, seven color palettes, and seven times of day. Combined with the place--surface pairs, these dimensions provide approximately 2.3M background configurations.
    \item \textbf{Imaging and challenge conditions.} Each background is combined with six lighting conditions, four camera styles, and 23 observation conditions. The effects include defocus and motion blur, JPEG artifacts, low-light noise, low contrast, hard shadows, reflections, distractors, small hand scale, edge composition, and partial shadow occlusion. Together, these dimensions provide approximately 1.3B structured prompt combinations.
\end{itemize}

\paragraph{Geometry-constrained hand-object prompting.}
To preserve the hand geometry of the rendered control image, we adopt a strict prompting strategy that explicitly instructs the generation model to preserve the rendered hand and object regions and prohibits regenerating either component. It further enumerates the geometric attributes that must remain unchanged: hand pose and handedness, finger order and fingertip locations, wrist position, object shape, scale, position and orientation, and, critically, the hand--object contact and front--back occlusion relationships. Only parts outside the rendered hand--object foreground may be edited to synthesize the scene, lighting, and camera appearance. This asymmetric prompting design decouples open-ended environmental synthesis from geometry-preserved rendering, preserving accurate hand-object geometry while retaining the scalability and visual diversity of a large image-generation model.

\paragraph{Geometry-consistency filtering.}
Image generation can occasionally alter finger silhouettes, move the hand, or create additional hands. We therefore validate each generated image against its rendered geometry before adding it to HandVista. We use the SOTA promptable segmentation model SAM3~\cite{carion2026sam} to extract a hand mask $\hat{\mathbf{M}}$ from $\tilde{\mathbf{I}}$. 
We compare it with the rendered reference mask $\mathbf{M}$ using IoU.
We accept a sample only if its mask overlap exceeds a specified threshold. Specifically, we set the IoU threshold to 0.9. Finally, the accepted images and their inherited annotations are included into training datasets.

\subsection{Training with HandVista}
\label{sec:training}

To validate the effectiveness of our synthetic HandVista dataset, we train and evaluate models based on WiLoR, a state-of-the-art method for monocular 3D hand pose estimation. WiLoR takes cropped hand images as input, adopts a ViT-H backbone, and appends additional MANO tokens to the ViT input sequence to regress the MANO pose $\hat{\boldsymbol{\theta}}$, shape $\hat{\boldsymbol{\beta}}$, and hand position parameters $\hat{\mathbf{c}}=(\hat{s},\hat{t}_x,\hat{t}_y)$.

\paragraph{Camera conditioning.}
A key distinction of HandVista from previous synthetic hand datasets is that we explicitly diversify both hand locations and camera focal lengths during synthesis. As shown in Fig.~\ref{fig:position}, identical MANO poses rendered at different image locations can produce substantially different cropped appearances due to perspective effects. Such variations are largely absent from previous synthetic datasets, where hands are predominantly rendered near the image center.

To exploit this perspective diversity, the reconstruction model must retain the camera context lost during hand cropping. Following prior camera-aware reconstruction methods~\cite{patel2025camerahmr, li2022cliff}, we augment WiLoR with a box token encoding the hand location and scale relative to the camera intrinsics. Given the full-image box center $(c_x,c_y)$, box size $b$, image dimensions $(W,H)$, and focal length $f$, the token is defined as
\begin{equation}
    \mathbf{b}=\left[\frac{c_x-W/2}{f},\frac{c_y-H/2}{f},\frac{b}{f}\right].
    \label{eq:bbox_token}
\end{equation}
After linear embedding, the box token is prepended to the MANO regression and image tokens, providing camera context that cannot be reliably recovered from a normalized crop alone.

\begin{figure*}[t]
  \centering
  \includegraphics[width=0.95\textwidth]{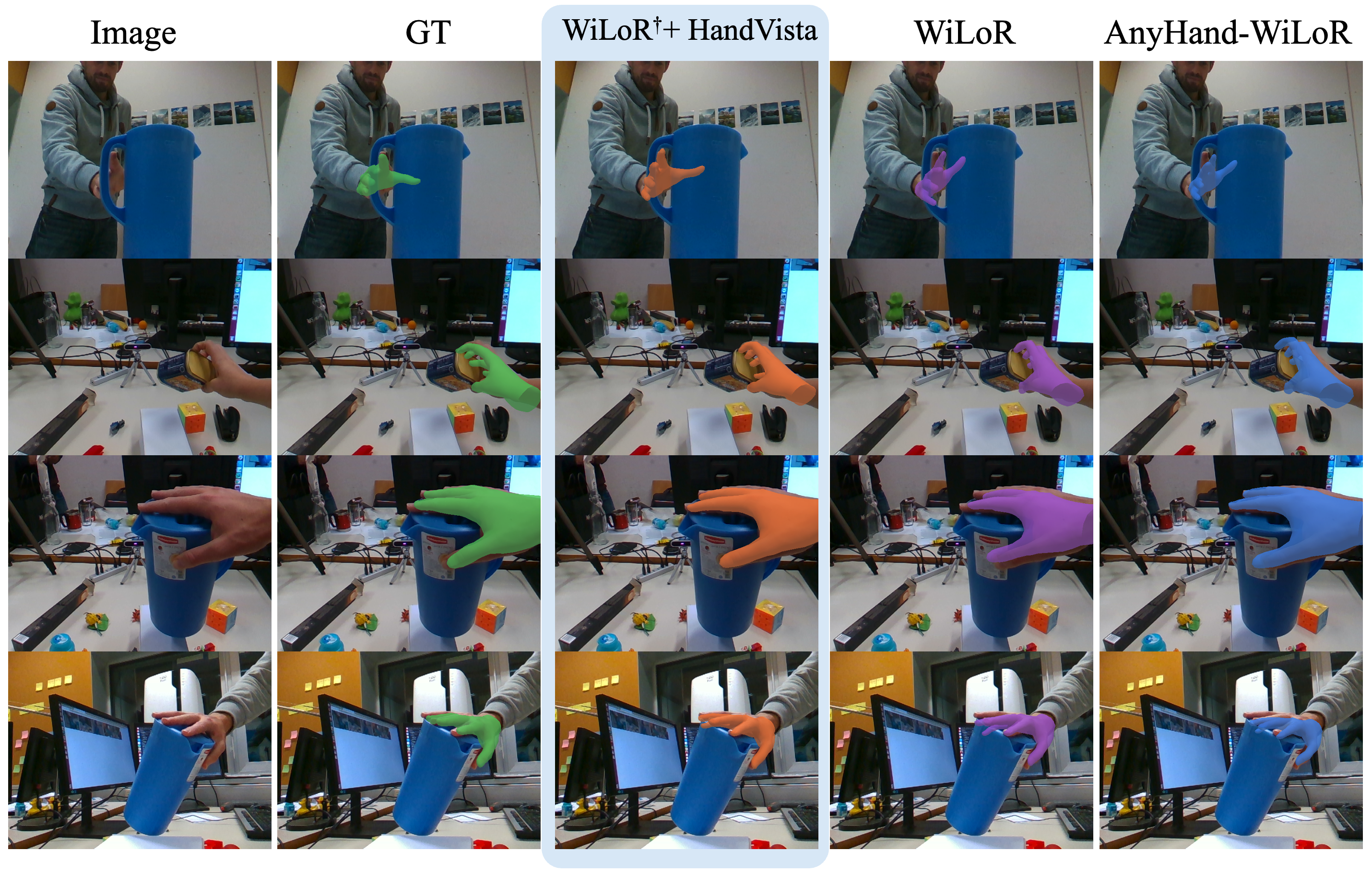}
  \vspace{-0.3cm}
  \caption{\textbf{Qualitative comparison.} Visual comparison with WiLoR and WiLoR trained with AnyHand on the HO3D testset.}
  \label{fig:qualitative}
  \vspace{-0.3cm}
\end{figure*}

\paragraph{Perspective-consistent projection.}
The original WiLoR uses a fixed, large virtual focal length for all samples, and thus does not explicitly model sample-specific perspective variations. In contrast, we project the predicted 3D joints in the full image using the per-sample focal length provided by HandVista, enabling perspective-consistent supervision and hand localization under the corresponding camera geometry. We refer to WiLoR equipped with the camera-aware box token and perspective-consistent projection as WiLoR$^\dagger$.

\paragraph{Training objective.}
The total reconstruction objective is
\begin{equation}
    \mathcal{L}=
    \lambda_{2\mathrm{D}}\mathcal{L}_{2\mathrm{D}}
    +\lambda_{3\mathrm{D}}\mathcal{L}_{3\mathrm{D}}
    +\lambda_{\theta}\mathcal{L}_{\theta}
    +\lambda_{\beta}\mathcal{L}_{\beta},
    \label{eq:training_loss}
\end{equation}
where $\mathcal{L}_{2\mathrm{D}}$ is a confidence-weighted $\ell_1$ loss on projected joints, $\mathcal{L}_{3\mathrm{D}}$ is a wrist-aligned $\ell_1$ loss on 3D joints, and $\mathcal{L}_{\theta}$ and $\mathcal{L}_{\beta}$ supervise the MANO pose and shape, respectively.
\section{Experiments}

\paragraph{Training configuration.}
We use the original WiLoR training data as our base training set, which contains approximately 4.2M images. Each training batch is constructed by sampling from different datasets according to predefined sampling weights. When jointly training with HandVista, we follow the sampling strategy of~\cite{si2026anyhand} and set the sampling probabilities of the base training set and HandVista to 0.6 and 0.4, respectively.

\subsection{Comparison with the State of the Art Models}

We evaluate our model on the FreiHAND~\cite{zimmermann2019freihand} and
HO-3D v2~\cite{hampali2020ho3d} benchmarks. Tables~\ref{tab:freihand_results}
and~\ref{tab:ho3d_results} compare WiLoR$^\dagger$ trained with HandVista
against recent state-of-the-art methods.
On FreiHAND, WiLoR$^\dagger$ w/ HandVista achieves a PA-MPJPE of
5.36\,mm, outperforming both the original WiLoR
and its AnyHand-trained version. Similar improvements are observed on
HO-3D v2, where our model obtains the best AUC$_\mathrm{J}$, PA-MPJPE,
AUC$_\mathrm{V}$, PA-MPVPE, and F@5 scores among the compared methods.
In particular, compared with AnyHand-WiLoR, HandVista reduces
PA-MPJPE from 7.36\,mm to 7.27\,mm, while improving F@5 from 0.649 to 0.663.
These consistent gains across both benchmarks indicate that HandVista provides consistent benefits for monocular
3D hand reconstruction across different evaluation benchmarks.

\begin{table*}[t]
\centering
\caption{\textbf{Ablation study on data configurations, including hand-position sampling, data scale and pose source.} PA-MPJPE and PA-MPVPE are reported in millimeters.}
\vspace{-0.3cm}
\label{tab:ablation_study}
\scriptsize
\setlength{\tabcolsep}{3.2pt}
\resizebox{\textwidth}{!}{%
\begin{tabular}{@{}llcccccccc@{}}
\toprule
& & \multicolumn{4}{c}{\textbf{FreiHAND}} & \multicolumn{4}{c}{\textbf{HO-3D v2}} \\
\cmidrule(lr){3-6} \cmidrule(lr){7-10}
\textbf{Ablation} & \textbf{Data config}
& \textbf{PA-MPJPE} $\downarrow$ & \textbf{PA-MPVPE} $\downarrow$ & \textbf{F@5} $\uparrow$ & \textbf{F@15} $\uparrow$
& \textbf{PA-MPJPE} $\downarrow$ & \textbf{PA-MPVPE} $\downarrow$ & \textbf{F@5} $\uparrow$ & \textbf{F@15} $\uparrow$ \\
\midrule
Hand position
& Centered only & 5.44 & 5.10 & 0.824 & \textbf{0.994} & 7.66 & 7.93 & 0.642 & 0.980 \\
\midrule
Pose source
& w/o Gen. poses & 5.47 & 5.21 & 0.816 & 0.993 & 7.36 & 7.62 & 0.658 & \textbf{0.983} \\
\midrule
\multirow{3}{*}{Data scale}
& HandVista 3M & 5.55 & 5.25 & 0.814 & 0.992 & 7.73  & 8.01 & 0.636 & 0.980 \\
& HandVista 6M & 5.48 & 5.19 & 0.817 & 0.993 & 7.33 & 7.58  & 0.660 & \textbf{0.983} \\
& HandVista 9.3M & \textbf{5.36} & \textbf{5.01} & \textbf{0.828} & \textbf{0.994} & \textbf{7.27}	& \textbf{7.53}	& \textbf{0.663}	& \textbf{0.983} \\
\bottomrule
\end{tabular}%
}
\vspace{-0.5cm}
\end{table*}

\subsection{Qualitative Comparison}

We qualitatively compare our model with the original WiLoR and WiLoR trained with AnyHand on the HO-3D test set, as shown in Fig.~\ref{fig:qualitative}, with all reconstructions projected using the real camera focal length. 
WiLoR and AnyHand-WiLoR are inferred using their respective official virtual focal lengths. We then use PnP to transform their predictions into the 3D coordinates corresponding to the real camera focal length.
In the first row, our model reconstructs the hand more accurately under severe object occlusion than both WiLoR and AnyHand-WiLoR.
The second row shows that our method achieves more accurate global hand rotation estimation. Both WiLoR and AnyHand-WiLoR exhibit noticeable errors in wrist orientation.
In the third example, our reconstruction closely matches the scale of the observed hand.
Finally, the last row shows that our method also achieves more accurate finger alignment.
Overall, these qualitative results show that our model performs better in challenging cases.

\subsection{Ablation Study}

\noindent \textbf{The effect of random hand positions.}
To evaluate the performance gains brought by increased diversity in hand locations, we conduct an ablation study using only the centered-hand samples from our synthetic dataset while keeping all other training settings unchanged. Specifically, we exclude samples generated with positional offsets, resulting in a 2.5M-sample subset in which the hands are predominantly centered in the image. As shown in the results, training exclusively on these centered-hand samples leads to a substantial performance degradation on the HO3D benchmark, where hand locations exhibit considerably greater spatial variation. In contrast, the impact on FreiHAND is relatively limited, as hands in its test set are largely centered.
These results highlight the importance of diversifying hand locations during synthetic data generation. Existing synthetic hand datasets, such as AnyHand, predominantly place hands at the image center and therefore do not explicitly account for this source of spatial diversity.

\noindent \textbf{Impact of the data scale.}
To further investigate the effect of synthetic data scale on hand reconstruction accuracy, we compare models trained on randomly sampled subsets of 3M and 6M examples from the full synthetic dataset, while keeping all other training settings unchanged. Increasing the training data from 3M to 6M samples, and further from 6M to the full 9.3M dataset, consistently improves performance across all benchmarks.
These results demonstrate the effectiveness of scaling up synthetic training data. A larger dataset provides broader coverage of hand poses, hand appearances and textures, backgrounds, and illumination conditions, thereby improving the diversity of the training distribution and the generalization capability of the resulting model. Notably, HandVista contains 9.3M synthetic samples, substantially exceeding the scale of prior synthetic hand datasets.

\noindent \textbf{Ablation of the pose source.}
To investigate the impact of different hand pose sources on the effectiveness of the synthetic dataset, we remove the samples generated from generative pose sources (i.e., DPoser-Hand and GraspXL), retaining only the samples constructed from poses sampled from existing datasets. We then train the model under the same training settings and evaluate its performance.
The results show a clear performance degradation when the generative pose sources are excluded. This suggests that generative pose sources can complement the pose distributions covered by existing datasets by introducing additional hand configurations, thereby improving the diversity of the training data and the overall performance of the model.

\begin{figure}[t]
  \centering
  \includegraphics[width=\linewidth]{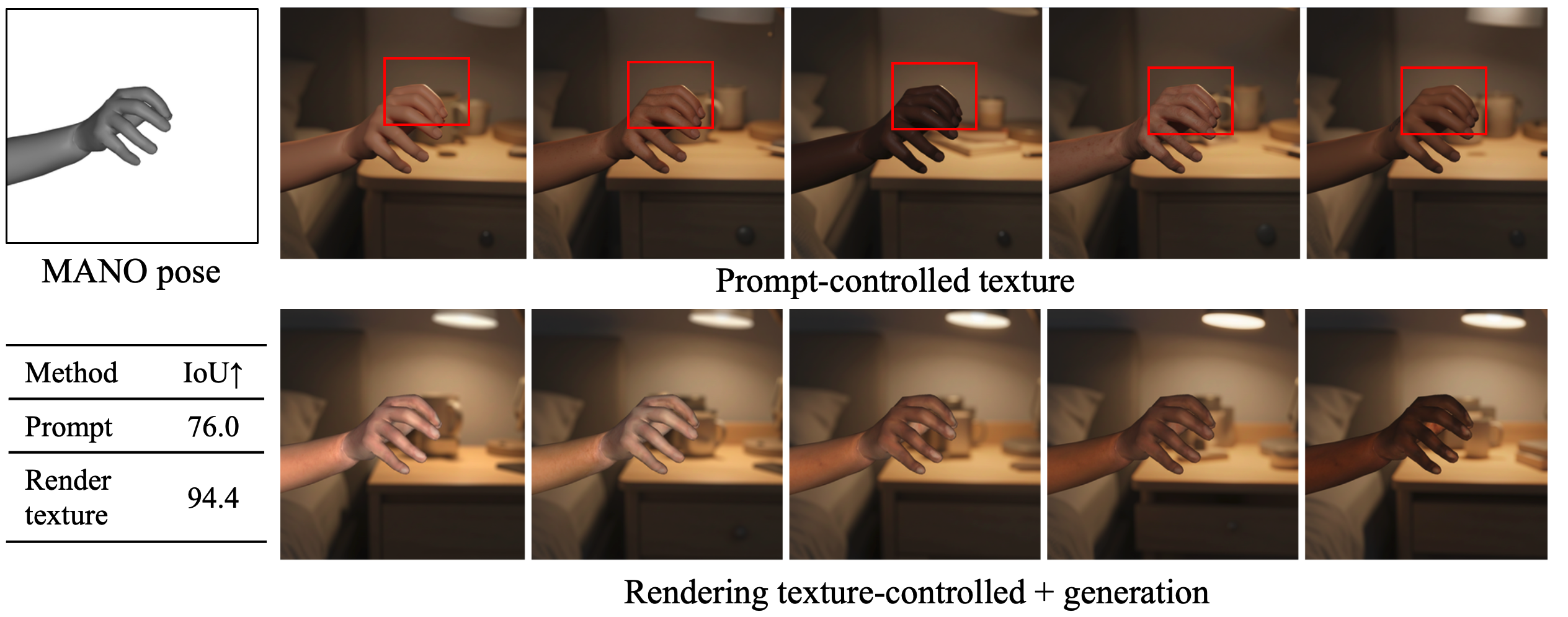}
  \caption{\textbf{Comparison of hand texture control methods.}}
  \label{fig:texture_control}
  \vspace{-0.3cm}
\end{figure}

\noindent \textbf{Ablation of hand texture control method.}
We compare two strategies for introducing hand-appearance diversity. The first directly specifies skin tone and local appearance attributes through the generation prompt. The second first applies the desired appearance using a texture atlas during mesh rendering and then instructs the image generator to preserve the rendered hand while synthesizing only the surrounding scene. As illustrated in Fig.~\ref{fig:texture_control}, prompt-based appearance control is more likely to disrupt the underlying hand geometry. In contrast, rendering the texture into the control image provides a direct pixel-level appearance constraint and yields substantially more consistent hand geometry across texture variations. We quantify this effect on 320 images for each method. Rendering-based texture control improves the mean mask IoU from $76.0$ to $94.4$. 

\section{Conclusions}

We introduce HandVista, a large-scale synthetic dataset designed for monocular 3D hand reconstruction. HandVista combines geometry-controlled rendering with image generation to preserve accurate hand geometry while increasing the diversity and realism of training data. By explicitly covering variations in hand location, camera focal length, object occlusion, and appearance, our pipeline addresses key limitations of existing synthetic datasets. We also incorporate full-body rendering to capture realistic self-occlusion and body backgrounds. Building on WiLoR, we further develop WiLoR$^\dagger$ with camera-conditioned inputs and projection using the actual camera intrinsics, and use it to systematically evaluate the contribution of HandVista through extensive data ablations. When jointly trained on existing datasets and HandVista, WiLoR$^\dagger$ achieves state-of-the-art performance on multiple benchmarks.

\subsection*{LLM Usage Statement}

We acknowledge the use of GPT for refining author-produced text and research materials, generating related-work and code drafts, and providing reviewer-style manuscript feedback. The authors reviewed the outputs and take full responsibility for all submitted content.

{
    \small
    \bibliographystyle{ieeenat_fullname}
    \bibliography{main}

@String(CVPR= {IEEE Conf. Comput. Vis. Pattern Recog.})

@String(ICCV= {Int. Conf. Comput. Vis.})

@String(CVPR  = {CVPR})

@String(ICCV  = {ICCV})

@inproceedings{zimmermann2019freihand,
  title={Freihand: A dataset for markerless capture of hand pose and shape from single rgb images},
  author={Zimmermann, Christian and Ceylan, Duygu and Yang, Jimei and Russell, Bryan and Argus, Max and Brox, Thomas},
  booktitle={ICCV},
  pages={813--822},
  year={2019}
}

@inproceedings{hampali2020ho3d,
  title={Honnotate: A method for 3d annotation of hand and object poses},
  author={Hampali, Shreyas and Rad, Mahdi and Oberweger, Markus and Lepetit, Vincent},
  booktitle={CVPR},
  pages={3196--3206},
  year={2020}
}

@inproceedings{jiang2023probabilistic,
  title={A probabilistic attention model with occlusion-aware texture regression for 3d hand reconstruction from a single rgb image},
  author={Jiang, Zheheng and Rahmani, Hossein and Black, Sue and Williams, Bryan M},
  booktitle={CVPR},
  pages={758--767},
  year={2023}
}

@inproceedings{pavlakos2024hamer,
  title={Reconstructing hands in 3d with transformers},
  author={Pavlakos, Georgios and Shan, Dandan and Radosavovic, Ilija and Kanazawa, Angjoo and Fouhey, David and Malik, Jitendra},
  booktitle={CVPR},
  pages={9826--9836},
  year={2024}
}

@article{dong2024hamba,
  title={Hamba: Single-view 3d hand reconstruction with graph-guided bi-scanning mamba},
  author={Dong, Haoye and Chharia, Aviral and Gou, Wenbo and Vicente Carrasco, Francisco and De la Torre, Fernando D},
  journal={NeurIPS},
  volume={37},
  pages={2127--2160},
  year={2024}
}

@inproceedings{potamias2024wilor,
  title={Wilor: End-to-end 3d hand localization and reconstruction in-the-wild},
  author={Potamias, Rolandos Alexandros and Zhang, Jinglei and Deng, Jiankang and Zafeiriou, Stefanos},
  booktitle={CVPR},
  pages={12242--12254},
  year={2025}
}

@inproceedings{zimmermann2017rhd,
  title={Learning to estimate 3d hand pose from single rgb images},
  author={Zimmermann, Christian and Brox, Thomas},
  booktitle={ICCV},
  pages={4903--4911},
  year={2017}
}

@inproceedings{hasson2019obman,
  title={Learning joint reconstruction of hands and manipulated objects},
  author={Hasson, Yana and Varol, Gul and Tzionas, Dimitrios and Kalevatykh, Igor and Black, Michael J and Laptev, Ivan and Schmid, Cordelia},
  booktitle={CVPR},
  pages={11807--11816},
  year={2019}
}

@article{gao2022dartset,
  title={DART: Articulated hand model with diverse accessories and rich textures},
  author={Gao, Daiheng and Xiu, Yuliang and Li, Kailin and Yang, Lixin and Wang, Feng and Zhang, Peng and Zhang, Bang and Lu, Cewu and Tan, Ping},
  journal={NeurIPS},
  volume={35},
  pages={37055--37067},
  year={2022}
}

@article{moon2023re-interhand,
  title={A dataset of relighted 3D interacting hands},
  author={Moon, Gyeongsik and Saito, Shunsuke and Xu, Weipeng and Joshi, Rohan and Buffalini, Julia and Bellan, Harley and Rosen, Nicholas and Richardson, Jesse and Mize, Mallorie and De Bree, Philippe and others},
  journal={NeurIPS},
  volume={36},
  pages={17689--17701},
  year={2023}
}

@inproceedings{li2023renderih,
  title={Renderih: A large-scale synthetic dataset for 3d interacting hand pose estimation},
  author={Li, Lijun and Tian, Linrui and Zhang, Xindi and Wang, Qi and Zhang, Bang and Bo, Liefeng and Liu, Mengyuan and Chen, Chen},
  booktitle={ICCV},
  pages={20395--20405},
  year={2023}
}

@inproceedings{zhao2025analyzing,
  title={Analyzing the Synthetic-to-Real Domain Gap in 3D Hand Pose Estimation},
  author={Zhao, Zhuoran and Yang, Linlin and Sun, Pengzhan and Hui, Pan and Yao, Angela},
  booktitle={CVPR},
  pages={12255--12265},
  year={2025}
}

@article{si2026anyhand,
  title={AnyHand: A Large-Scale Synthetic Dataset for RGB (-D) Hand Pose Estimation},
  author={Si, Chen and Liu, Yulin and Ai, Bo and Xie, Jianwen and Potamias, Rolandos Alexandros and Zheng, Chuanxia and Su, Hao},
  journal={arXiv preprint arXiv:2603.25726},
  year={2026}
}

@inproceedings{ge2016robust,
  title={Robust 3d hand pose estimation in single depth images: from single-view cnn to multi-view cnns},
  author={Ge, Liuhao and Liang, Hui and Yuan, Junsong and Thalmann, Daniel},
  booktitle={Proceedings of the IEEE conference on computer vision and pattern recognition},
  pages={3593--3601},
  year={2016}
}

@inproceedings{kyriazis2011efficient,
  title={Efficient model-based 3d tracking of hand articulations using kinect},
  author={Kyriazis, Nicholas and Oikonomidis, Iason},
  booktitle={Procedings of the British Machine Vision Conference 2011},
  year={2011}
}

@inproceedings{tagliasacchi2015robust,
  title={Robust articulated-icp for real-time hand tracking},
  author={Tagliasacchi, Andrea and Schr{\"o}der, Matthias and Tkach, Anastasia and Bouaziz, Sofien and Botsch, Mario and Pauly, Mark},
  booktitle={Computer graphics forum},
  volume={34},
  number={5},
  pages={101--114},
  year={2015},
  organization={Wiley Online Library}
}

@inproceedings{boukhayma20193d,
  title={3d hand shape and pose from images in the wild},
  author={Boukhayma, Adnane and Bem, Rodrigo de and Torr, Philip HS},
  booktitle={Proceedings of the IEEE/CVF conference on computer vision and pattern recognition},
  pages={10843--10852},
  year={2019}
}

@article{romero2022embodied,
  title={Embodied hands: Modeling and capturing hands and bodies together},
  author={Romero, Javier and Tzionas, Dimitrios and Black, Michael J},
  journal={arXiv preprint arXiv:2201.02610},
  year={2022}
}

@inproceedings{zhang2019end,
  title={End-to-end hand mesh recovery from a monocular rgb image},
  author={Zhang, Xiong and Li, Qiang and Mo, Hong and Zhang, Wenbo and Zheng, Wen},
  booktitle={2019 IEEE/CVF International Conference on Computer Vision (ICCV)},
  pages={2354--2364},
  year={2019},
  organization={IEEE}
}

@inproceedings{baek2019pushing,
  title={Pushing the envelope for rgb-based dense 3d hand pose estimation via neural rendering},
  author={Baek, Seungryul and Kim, Kwang In and Kim, Tae-Kyun},
  booktitle={2019 IEEE/CVF Conference on Computer Vision and Pattern Recognition (CVPR)},
  pages={1067--1076},
  year={2019},
  organization={IEEE}
}

@article{kulon2019single,
  title={Single image 3d hand reconstruction with mesh convolutions},
  author={Kulon, Dominik and Wang, Haoyang and G{\"u}ler, Riza Alp and Bronstein, Michael and Zafeiriou, Stefanos},
  journal={arXiv preprint arXiv:1905.01326},
  year={2019}
}

@inproceedings{kulon2020weakly,
  title={Weakly-supervised mesh-convolutional hand reconstruction in the wild},
  author={Kulon, Dominik and Guler, Riza Alp and Kokkinos, Iasonas and Bronstein, Michael M and Zafeiriou, Stefanos},
  booktitle={Proceedings of the IEEE/CVF conference on computer vision and pattern recognition},
  pages={4990--5000},
  year={2020}
}

@inproceedings{park2022handoccnet,
  title={Handoccnet: Occlusion-robust 3d hand mesh estimation network},
  author={Park, JoonKyu and Oh, Yeonguk and Moon, Gyeongsik and Choi, Hongsuk and Lee, Kyoung Mu},
  booktitle={2022 IEEE/CVF Conference on Computer Vision and Pattern Recognition (CVPR)},
  pages={1486--1495},
  year={2022},
  organization={IEEE}
}

@inproceedings{oh2023recovering,
  title={Recovering 3d hand mesh sequence from a single blurry image: A new dataset and temporal unfolding},
  author={Oh, Yeonguk and Park, JoonKyu and Kim, Jaeha and Moon, Gyeongsik and Lee, Kyoung Mu},
  booktitle={2023 IEEE/CVF Conference on Computer Vision and Pattern Recognition (CVPR)},
  pages={554--563},
  year={2023},
  organization={IEEE}
}

@inproceedings{mueller2018ganerated,
  title={Ganerated hands for real-time 3d hand tracking from monocular rgb},
  author={Mueller, Franziska and Bernard, Florian and Sotnychenko, Oleksandr and Mehta, Dushyant and Sridhar, Srinath and Casas, Dan and Theobalt, Christian},
  booktitle={2018 IEEE/CVF conference on computer vision and pattern recognition},
  pages={49--59},
  year={2018},
  organization={IEEE}
}

@inproceedings{xu2024handbooster,
  title={Handbooster: Boosting 3d hand-mesh reconstruction by conditional synthesis and sampling of hand-object interactions},
  author={Xu, Hao and Li, Haipeng and Wang, Yinqiao and Liu, Shuaicheng and Fu, Chi-Wing},
  booktitle={2024 IEEE/CVF Conference on Computer Vision and Pattern Recognition (CVPR)},
  pages={10159--10169},
  year={2024},
  organization={IEEE}
}

@inproceedings{zhang2024hoidiffusion,
  title={Hoidiffusion: Generating realistic 3d hand-object interaction data},
  author={Zhang, Mengqi and Fu, Yang and Ding, Zheng and Liu, Sifei and Tu, Zhuowen and Wang, Xiaolong},
  booktitle={2024 IEEE/CVF Conference on Computer Vision and Pattern Recognition (CVPR)},
  pages={8521--8531},
  year={2024},
  organization={IEEE}
}

@inproceedings{park2024attentionhand,
  title={AttentionHand: Text-driven controllable hand image generation for 3D hand reconstruction in the wild},
  author={Park, Junho and Kong, Kyeongbo and Kang, Suk-Ju},
  booktitle={European Conference on Computer Vision},
  pages={329--345},
  year={2024},
  organization={Springer}
}

@inproceedings{chen2025foundhand,
  title={Foundhand: Large-scale domain-specific learning for controllable hand image generation},
  author={Chen, Kefan and Min, Chaerin and Zhang, Linguang and Hampali, Shreyas and Keskin, Cem and Sridhar, Srinath},
  booktitle={2025 IEEE/CVF Conference on Computer Vision and Pattern Recognition (CVPR)},
  pages={17448--17460},
  year={2025},
  organization={IEEE}
}

@article{zhao2026sesahand,
  title={SesaHand: Enhancing 3D Hand Reconstruction via Controllable Generation with Semantic and Structural Alignment},
  author={Zhao, Zhuoran and Kong, Xianghao and Yang, Linlin and Wei, Zheng and Hui, Pan and Rao, Anyi},
  journal={arXiv preprint arXiv:2603.00443},
  year={2026}
}

@article{gao2022dart,
  title={Dart: Articulated hand model with diverse accessories and rich textures},
  author={Gao, Daiheng and Xiu, Yuliang and Li, Kailin and Yang, Lixin and Wang, Feng and Zhang, Peng and Zhang, Bang and Lu, Cewu and Tan, Ping},
  journal={Advances in Neural Information Processing Systems},
  volume={35},
  pages={37055--37067},
  year={2022}
}

@article{zheng2026egoscale,
  title={Egoscale: Scaling dexterous manipulation with diverse egocentric human data},
  author={Zheng, Ruijie and Niu, Dantong and Xie, Yuqi and Wang, Jing and Xu, Mengda and Jiang, Yunfan and Casta{\~n}eda, Fernando and Hu, Fengyuan and Tan, You Liang and Fu, Letian and others},
  journal={arXiv preprint arXiv:2602.16710},
  year={2026}
}

@misc{dyna2026dyna2,
  author = {{Dyna Robotics}},
  title  = {Dyna-2: A 1-Million-Hour Scaling Law
for World-Action Models},
  year   = {2026},
  month  = {August},
  url    = {https://dyna.co/dyna-2},
}

@article{li2025scalable,
  title={Scalable vision-language-action model pretraining for robotic manipulation with real-life human activity videos},
  author={Li, Qixiu and Deng, Yu and Liang, Yaobo and Luo, Lin and Zhou, Lei and Yao, Chengtang and Zeng, Lingqi and Feng, Zhiyuan and Liang, Huizhi and Xu, Sicheng and others},
  journal={arXiv preprint arXiv:2510.21571},
  year={2025}
}

@article{agarwal2026cosmos,
  title={Cosmos 3: Omnimodal world models for physical ai},
  author={Agarwal, Niket and Ali, Arslan and Allen, Jon and Antolini, Martin and Aubame, Adeline and Azzolini, Alisson and Bai, Junjie and Bala, Maciej and Balaji, Yogesh and Bapst, Josh and others},
  journal={arXiv preprint arXiv:2606.02800},
  year={2026}
}

@inproceedings{banerjee2025hot3d,
  title={Hot3d: Hand and object tracking in 3d from egocentric multi-view videos},
  author={Banerjee, Prithviraj and Shkodrani, Sindi and Moulon, Pierre and Hampali, Shreyas and Han, Shangchen and Zhang, Fan and Zhang, Linguang and Fountain, Jade and Miller, Edward and Basol, Selen and others},
  booktitle={2025 IEEE/CVF Conference on Computer Vision and Pattern Recognition (CVPR)},
  pages={7061--7071},
  year={2025},
  organization={IEEE}
}

@inproceedings{fan2023arctic,
  title={ARCTIC: A dataset for dexterous bimanual hand-object manipulation},
  author={Fan, Zicong and Taheri, Omid and Tzionas, Dimitrios and Kocabas, Muhammed and Kaufmann, Manuel and Black, Michael J and Hilliges, Otmar},
  booktitle={2023 IEEE/CVF Conference on Computer Vision and Pattern Recognition (CVPR)},
  pages={12943--12954},
  year={2023},
  organization={IEEE}
}

@inproceedings{chao2021dexycb,
  title={Dexycb: A benchmark for capturing hand grasping of objects},
  author={Chao, Yu-Wei and Yang, Wei and Xiang, Yu and Molchanov, Pavlo and Handa, Ankur and Tremblay, Jonathan and Narang, Yashraj S and Van Wyk, Karl and Iqbal, Umar and Birchfield, Stan and others},
  booktitle={2021 IEEE/CVF Conference on Computer Vision and Pattern Recognition (CVPR)},
  pages={9040--9049},
  year={2021},
  organization={IEEE}
}

@misc{google2025nanobananapro,
 title={Introducing Nano Banana Pro},
 author={{Google}},
 year={2025},
 url={https://blog.google/innovation-and-ai/products/nano-banana-pro/},
}

@misc{openai2026gptimage2,
 title={Introducing ChatGPT Images 2.0},
 author={{OpenAI}},
 year={2026},
 url={https://openai.com/index/introducing-chatgpt-images-2-0/},
}

@article{chen2026boogu,
  title={Boogu-Image-0.1: Boosting Open-Source Unified Multimodal Understanding and Generation},
  author={Chen, Guoxuan and Xiao, Chufeng and Yang, Haoran and Xie, Siyue and Huang, Binxiao and Zhang, Ming and Chau, Cheuk Him and Fu, Xinyu and Lian, Yingzhao and Li, Tom SY and others},
  journal={arXiv preprint arXiv:2607.13125},
  year={2026}
}

@inproceedings{patel2025camerahmr,
  title={Camerahmr: Aligning people with perspective},
  author={Patel, Priyanka and Black, Michael J},
  booktitle={2025 International Conference on 3D Vision (3DV)},
  pages={1562--1571},
  year={2025},
  organization={IEEE}
}

@inproceedings{li2022cliff,
  title={Cliff: Carrying location information in full frames into human pose and shape estimation},
  author={Li, Zhihao and Liu, Jianzhuang and Zhang, Zhensong and Xu, Songcen and Yan, Youliang},
  booktitle={European Conference on Computer Vision},
  pages={590--606},
  year={2022},
  organization={Springer}
}

@inproceedings{carion2026sam,
  title={Sam 3: Segment anything with concepts},
  author={Carion, Nicolas and Gustafson, Laura and Hu, Yuan-Ting and Debnath, Shoubhik and Hu, Ronghang and Suris Coll-Vinent, Didac and Ryali, Chaitanya and Alwala, Kalyan Vasudev and Khedr, Haitham and Huang, Andrew and others},
  booktitle={International conference on learning representations},
  volume={2026},
  pages={138846--138923},
  year={2026}
}

@article{chen2026forehoi,
  title={ForeHOI: Feed-forward 3D Object Reconstruction from Daily Hand-Object Interaction Videos},
  author={Chen, Yuantao and Chang, Jiahao and Ye, Chongjie and Zhang, Chaoran and Fang, Zhaojie and Li, Chenghong and Han, Xiaoguang},
  journal={arXiv preprint arXiv:2602.06226},
  year={2026}
}

@inproceedings{zhang2024graspxl,
  title={Graspxl: Generating grasping motions for diverse objects at scale},
  author={Zhang, Hui and Christen, Sammy and Fan, Zicong and Hilliges, Otmar and Song, Jie},
  booktitle={European Conference on Computer Vision},
  pages={386--403},
  year={2024},
  organization={Springer}
}

@inproceedings{lu2025dposer,
  title={Dposer-x: Diffusion model as robust 3d whole-body human pose prior},
  author={Lu, Junzhe and Lin, Jing and Dou, Hongkun and Zeng, Ailing and Deng, Yue and Liu, Xian and Cai, Zhongang and Yang, Lei and Zhang, Yulun and Wang, Haoqian and others},
  booktitle={2025 IEEE/CVF International Conference on Computer Vision (ICCV)},
  pages={9988--9997},
  year={2025},
  organization={IEEE}
}

@inproceedings{deitke2023objaverse,
  title={Objaverse: A universe of annotated 3d objects},
  author={Deitke, Matt and Schwenk, Dustin and Salvador, Jordi and Weihs, Luca and Michel, Oscar and VanderBilt, Eli and Schmidt, Ludwig and Ehsani, Kiana and Kembhavi, Aniruddha and Farhadi, Ali},
  booktitle={Proceedings of the IEEE/CVF conference on computer vision and pattern recognition},
  pages={13142--13153},
  year={2023}
}

@article{tesch2026bedlam2,
  title={BEDLAM2. 0: Synthetic humans and cameras in motion},
  author={Tesch, Joachim and Becherini, Giorgio and Achar, Prerana and Yiannakidis, Anastasios and Kocabas, Muhammed and Patel, Priyanka and Black, Michael},
  journal={Advances in Neural Information Processing Systems},
  volume={38},
  year={2026}
}

@article{damen2020epic,
  title={The epic-kitchens dataset: Collection, challenges and baselines},
  author={Damen, Dima and Doughty, Hazel and Farinella, Giovanni Maria and Fidler, Sanja and Furnari, Antonino and Kazakos, Evangelos and Moltisanti, Davide and Munro, Jonathan and Perrett, Toby and Price, Will and others},
  journal={IEEE Transactions on Pattern Analysis and Machine Intelligence},
  volume={43},
  number={11},
  pages={4125--4141},
  year={2020},
  publisher={IEEE}
}
}

\clearpage
\setcounter{page}{1}
\maketitlesupplementary

\section{Implementation Details of Data Synthesis}
\label{sec:appendix}

This appendix provides implementation details for the HandVista data
construction and training pipelines.

\subsection{Pose Sources and Dataset Composition}
\label{sec:appendix_data_composition}

HandVista combines annotated poses from existing hand datasets with poses
sampled from generative hand-pose models. Table~\ref{tab:handomega_composition}
summarizes the composition of the final dataset used for training. The reported
numbers are the generated images retained after quality control. GraspXL is a
generative model for synthesizing hand grasp motions. GraspXL team already used the
model with objects from Objaverse~\cite{deitke2023objaverse} to construct a large-scale grasp-pose database. In HandVista, we directly use the pose database released by them rather than resampling poses with the model.

\subsection{Rendering Method}
\label{sec:appendix_geometry}

We use PyTorch3D as the rendering engine. Control images are
rendered at $512\times512$ pixels with $2\times$ supersampling and then
downsampled using area interpolation. The same PyTorch3D rasterization pipeline
produces both the textured RGB foreground and the binary hand reference mask.
For hand–object samples, we additionally render the object and the hand mask containing only the visible regions of the hand.

\subsection{Virtual Camera Sampling}
\label{sec:appendix_camera_sampling}

We provide the complete sampling procedure. Let $\mathbf{C}\in\mathbb{R}^3$ be the mean of the
camera-space hand vertices and let
$L=\lVert\mathbf{v}_{\max}-\mathbf{v}_{\min}\rVert_2$ denote the diagonal
extent of the 3D hand. We independently sample
\begin{equation}
    \log f \sim \mathcal{U}(\log 300,\log 1200),
    \qquad r\sim\mathcal{U}(0.2,0.7),
\end{equation}
and compute the target centroid depth
\begin{equation}
    Z=\operatorname{clip}\!\left(\frac{fL}{r\min(W,H)},0.2,3.0\right).
\end{equation}
Here, \(r\) controls the target hand scale relative to the shorter image dimension. We first translate the hand centroid to $(0,0,Z)$ and project the hand to
measure its image-space bounding-box width $w_b$ and height $h_b$. With the
maximum off-screen fraction denoted by $\delta=0.5$, the top-left corner of the
target box is sampled as
\begin{equation}
\begin{aligned}
    x_b & \sim\mathcal{U}(-\delta w_b,\,W-(1-\delta)w_b),\\
    y_b & \sim\mathcal{U}(-\delta h_b,\,H-(1-\delta)h_b).
\end{aligned}
\end{equation}
The desired projected hand-centroid location is then
$u_c=x_b+(W/2-x_b^{0})$ and $v_c=y_b+(H/2-y_b^{0})$, where
$(x_b^{0},y_b^{0})$ is the top-left corner obtained when the centroid is at the
principal point.  The camera-space translation is
\begin{equation}
    \scalebox{0.9}{$\displaystyle
    \mathbf{t}=\left[
    \frac{(u_c-W/2)Z}{f}-C_x,\;
    \frac{(v_c-H/2)Z}{f}-C_y,\;
    Z-C_z
    \right]^{\!\top}.$}
\end{equation}
This translation moves the hand centroid to the desired location.
We reject a proposal if any hand
vertex has depth below $10^{-3}$ meters or if fewer than $35\%$ of the hand
vertices project inside the image. 

After camera sampling, we project all joints and vertices with the stored
intrinsics. The training box is computed from the projected hand vertices and
expanded by a factor of $2.5$ before conversion to the square crop convention
used by WiLoR. 

\begin{table}[t]
\centering
\caption{\textbf{Pose sources and composition of HandVista.}
``Dataset'' denotes poses obtained from an existing annotated dataset, while
``generative'' denotes poses sampled from a learned pose model. The image counts
refer to the final quality-controlled training images and sum to approximately 9.3M.}
\label{tab:handomega_composition}
\small
\setlength{\tabcolsep}{4.5pt}
\resizebox{\linewidth}{!}{%
\begin{tabular}{@{}lllrr@{}}
\toprule
\textbf{Pose source} & \textbf{Source type} & \textbf{Hand setting} &
\textbf{Images} & \textbf{Fraction} \\
\midrule
FreiHAND~\cite{zimmermann2019freihand} & Dataset & Single hand & 434,697 & 4.68\% \\
HO-3D~\cite{hampali2020ho3d} & Dataset & Hand--object & 549,821 & 5.92\% \\
ForeHOI~\cite{chen2026forehoi} & Dataset & Hand--object & 1,750,849 & 18.86\% \\
DexYCB~\cite{chao2021dexycb} & Dataset & Hand--object & 115,446 & 1.24\% \\
ARCTIC~\cite{fan2023arctic} & Dataset & Hand--object & 390,988 & 4.21\% \\
HOT3D~\cite{banerjee2025hot3d} & Dataset & Hand--object & 600,087 & 6.46\% \\
DPoser-Hand~\cite{lu2025dposer} & Generative & Single hand & 3,818,350 & 41.13\% \\
GraspXL~\cite{zhang2024graspxl} & Generative & Hand--object & 1,624,381 & 17.50\% \\
\midrule
\textbf{Total} & -- & -- & \textbf{9,284,619} & \textbf{100.00\%} \\
\bottomrule
\end{tabular}%
}
\end{table}

\begin{table*}[t]
\centering
\caption{\textbf{Structured prompt components, examples, and combination counts.}
Examples are shortened prompt fragments. The preservation instruction is fixed
for a given control image. }
\label{tab:prompt_components}
\small
\setlength{\tabcolsep}{5pt}
\renewcommand{\arraystretch}{1.12}
\begin{tabular}{@{}p{0.25\textwidth}p{0.15\textwidth}p{0.55\textwidth}@{}}
\toprule
\textbf{Prompt component} & \textbf{No. of choices} & \textbf{Representative examples} \\
\midrule
Preservation instruction & 1 per control &
Keep the foreground pixel-faithful and unchanged; preserve fingertip locations,
finger order, and hand--object contact. \\
Place (21 categories) & 300 &
In a small apartment kitchen; over a workshop toolbench; on a forest path. \\
Background surface & 56 &
A marble countertop; a brushed metal work surface; grassy ground; no surface clause. \\
Background complexity & 4 &
Minimal uncluttered background; lightly cluttered background; busy realistic background. \\
Depth of field & 4 &
Strong shallow depth of field; moderately out-of-focus background; deeper focus casual photo. \\
Color palette & 7 &
Warm beige, brown, and amber tones; cool blue-gray tones; muted pastel colors. \\
Time of day & 7 &
Bright midday daylight ambience; warm golden-hour light; nighttime ambience lit by artificial lights. \\
Illumination & 6 &
Professional softbox lighting; warm desk-lamp lighting; colorful neon rim lighting. \\
Camera style & 4 &
Sharp smartphone photo; slightly noisy webcam image; close-up macro photo; mild JPEG compression artifacts. \\
Observation challenge & 23 &
Four challenge levels: none, low, medium, and high, containing 1, 6, 8, and 8
options, respectively. Medium-level examples: slight handheld motion blur,
low-light sensor noise, low hand--background contrast, and hard cast shadows. \\
\midrule
Valid place--surface pairs & 2,976 &
Sum of category-wise place counts times compatible surface counts. \\
Background configurations & 2,333,184 &
$2{,}976 \times 4 \times 4 \times 7 \times 7$. \\
\textbf{Total prompt configurations} & \textbf{1,287,917,568} &
$2{,}333{,}184 \times 6 \times 4 \times 23$ (approximately 1.29 billion). \\
\bottomrule
\end{tabular}
\end{table*}

\subsection{Structured Image Generation}
\label{sec:appendix_generation}

\paragraph{Prompt construction.}
Prompts are constructed by randomly combining different choices of each component, with the
random seed fixed during data generation. A prompt contains: (i) a geometry-preservation instruction;
(ii) scene and support-surface descriptions; (iii) background complexity,
depth of field, color palette, and time of day; (iv) illumination and camera
style; and (v) an optional observation challenge. 

Table~\ref{tab:prompt_components} lists the component libraries and representative
prompt fragments for the high-background-diversity and mixed-challenge settings.
Places are grouped into 21 semantic categories, and each place is paired only
with category-compatible surfaces. There are 55 selectable material or ground
types and an additional no-surface option that omits the surface clause. These
conditional choices yield 2,976 valid place--surface pairs, rather than the
unrestricted Cartesian product of the two libraries. The mixed-challenge
setting first selects no, low, medium, or high challenge with probabilities
$0.10$, $0.25$, $0.45$, and $0.20$, respectively, and then uniformly samples one
option within that level. Hand texture and object appearance are specified by
the rendered control and preserved, so they do not contribute additional
text-prompt choices.

For a fixed preservation instruction, the number of possible prompt
configurations is therefore
\begin{equation}
    \begin{aligned}
        N_{\mathrm{prompt}}
        &= 2{,}976 \times (4 \times 4 \times 7 \times 7) \\
        &\quad \times 6 \times 4 \times 23 \\
        &= 1{,}287{,}917{,}568 \approx 1.29 \times 10^9.
    \end{aligned}
    \label{eq:prompt_combinations}
\end{equation}
This is the size of the available discrete prompt space, not the number of
generated images.

\paragraph{Generation protocol.}
We specifically use Boogu-Image-0.1-Edit-Turbo~\cite{chen2026boogu}. Its pipeline uses a separate
Qwen3-VL-8B instruction encoder and an image encoder/decoder. We run all components in
bfloat16 without parameter quantization. For each sample, the model receives
one rendered control image and the structured instruction described above. We
use four denoising steps, text and image
guidance scales both set to $1.0$, empty-instruction guidance set to $0$, and
DMD conditioning noise set to $0$. The output resolution is the same as the control
resolution.

\begin{figure*}[t]
  \centering
  \vspace{-8pt}
  \includegraphics[width=\linewidth]{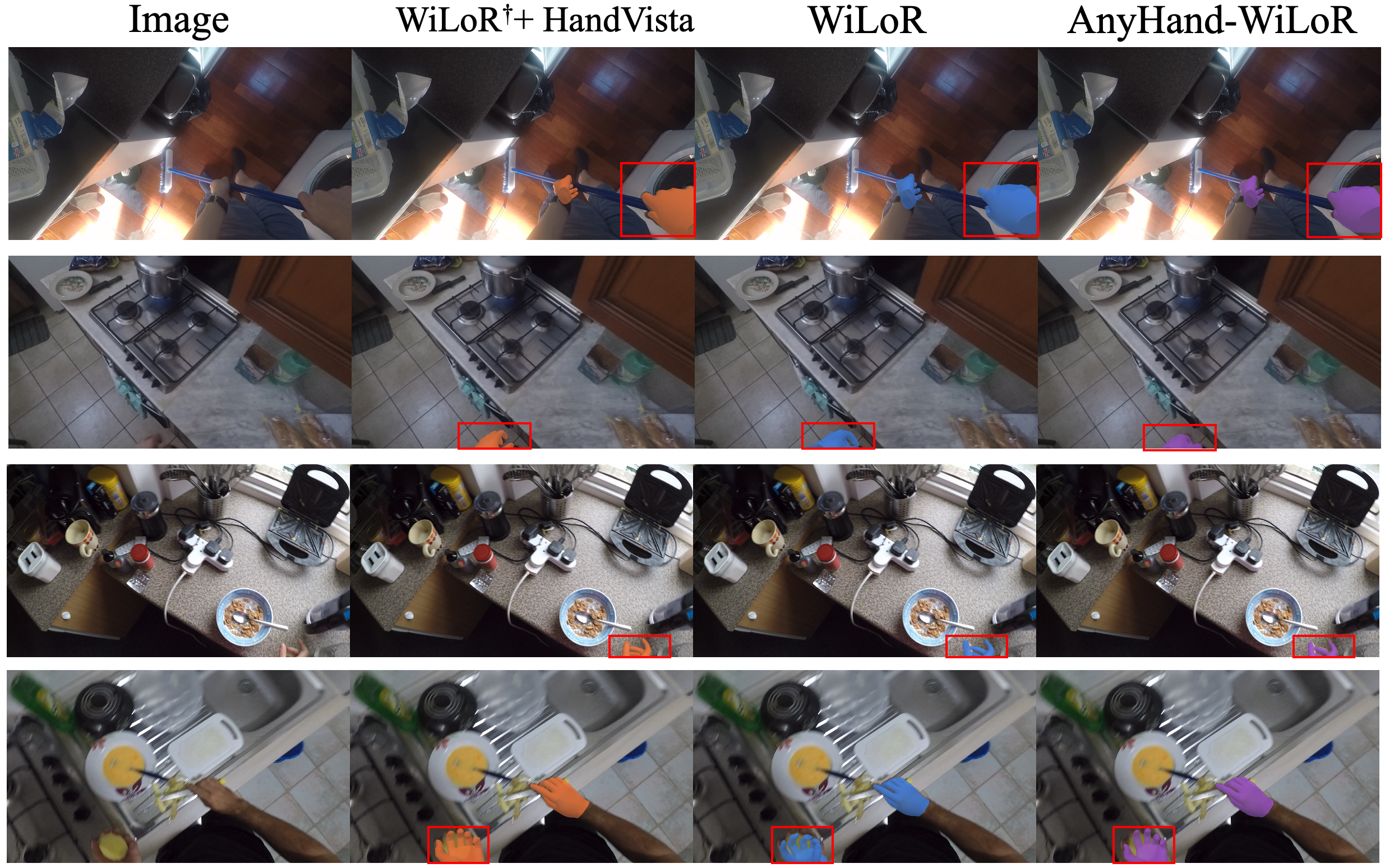}
  \caption{\textbf{Additional Qualitative Comparisons on In-the-Wild Data.} }
  \label{fig:in_the_wild}
\end{figure*}

\subsection{Geometry Quality Control}
\label{sec:appendix_filtering}

For a generated image, we obtain a hand mask using text-prompted SAM3~\cite{carion2026sam} segmentation. The intersection-over-union between the predicted mask and the rendered reference mask is computed. We retain samples with
$\operatorname{IoU}>0.9$. We also reject empty or degenerate detections and
require the predicted-to-reference mask-area ratio to lie in $[0.65,1.6]$.
For hand--object interaction images, the reference hand mask is obtained
by jointly rendering the hand and object and contains only the visible
hand region, excluding regions occluded by the object. Since SAM3 also
segments only the visible hand region, object occlusion does not affect
this comparison. Notably, SAM3 sometimes includes parts of the arm in the hand segmentation.
To address this issue, we compute IoU only within the minimum enclosing
circle of the ground-truth hand mask, excluding arm regions outside this
circle from the comparison.

\section{Training Details}
\label{sec:appendix_training}

\begin{figure}[t]
  \centering
  \includegraphics[width=\linewidth]{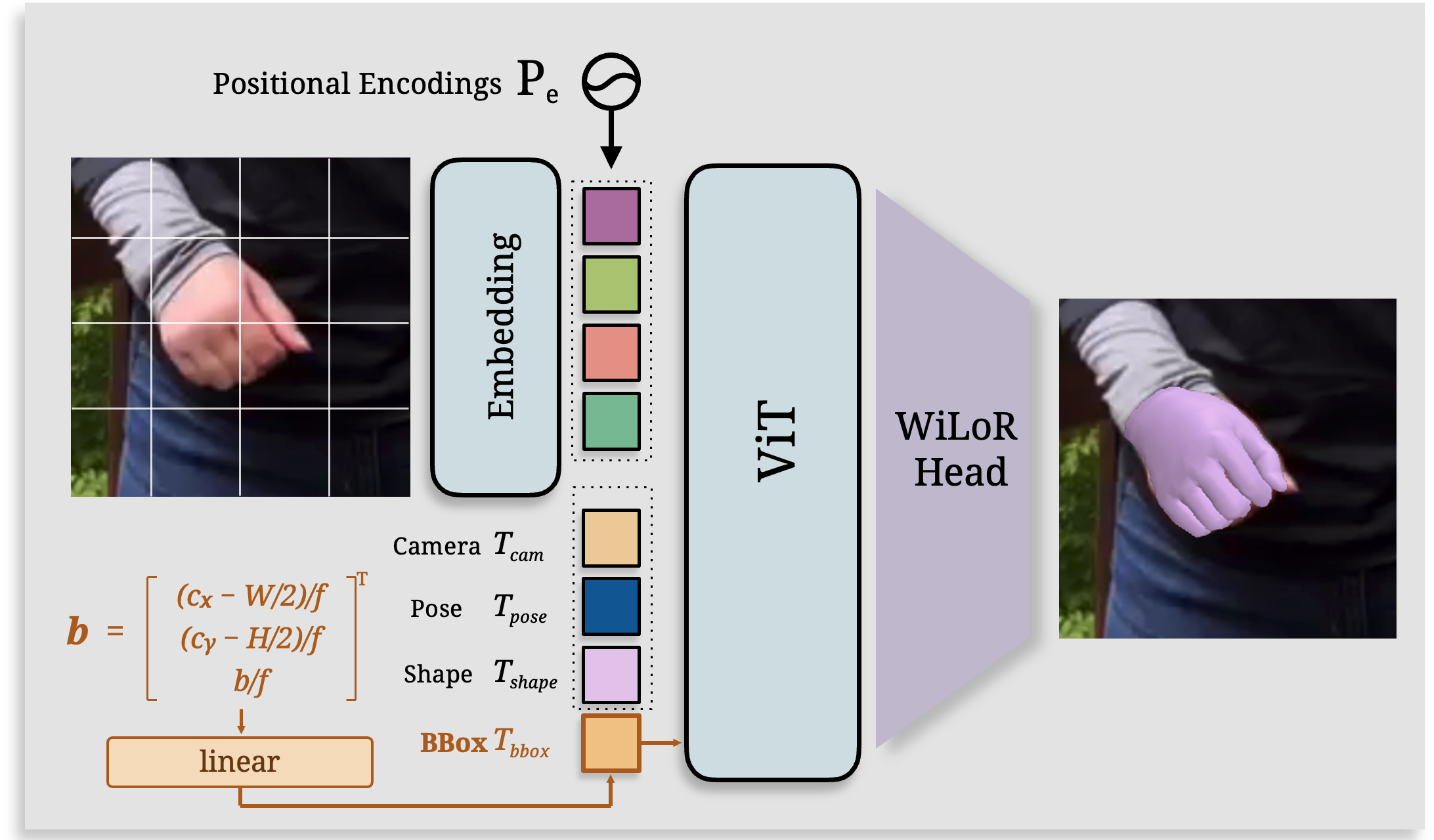}
  \caption{\textbf{WiLoR$^\dagger$ architecture.} The added bbox token (orange) encodes normalized full-image box geometry through a learned linear projection. }
  \label{fig:arch}
  \vspace{-0.5cm}
\end{figure}

\paragraph{Camera-aware forward pass.}
Given the full-image box center $(c_x,c_y)$, box size $b$, image dimensions $(W,H)$, and focal length $f$, We follow~\cite{patel2025camerahmr} to define
\begin{equation}
    \mathbf{b}=\left[\frac{c_x-W/2}{f},\frac{c_y-H/2}{f},\frac{b}{f}\right].
    \label{eq:bbox_token_appendix}
\end{equation}
As shown in~\cref{fig:arch}, the three-dimensional vector is mapped to the ViT
embedding dimension by a learned linear layer and prepended before the MANO pose, shape, camera, and image tokens. For samples with intrinsics $K$, we use
$f=K_{11}$. The network predicts the weak-perspective
crop camera $(s,t_x,t_y)$. We convert it to a full-image perspective
translation using
\begin{equation}
    \begin{aligned}
        T_z = \frac{2f}{bs}, \qquad
        & T_x = t_x+\frac{2(c_x-W/2)}{bs}, \\
        T_y &= t_y+\frac{2(c_y-H/2)}{bs}.
    \end{aligned}
    \label{eq:full_image_camera}
\end{equation}
The predicted 3D joints are projected with focal length $(f,f)$ and principal
point $(W/2,H/2)$ in the full image. The resulting points are then transformed
by the same affine mapping used to produce the $256\times256$ network crop and
normalized for the 2D keypoint loss. 

\paragraph{Optimization and augmentation.}
We initialize the ViT-H backbone with the pretrained ViTPose weights used by
the WiLoR training setup and
optimize the trainable parameters with AdamW, a learning rate of $10^{-5}$,
weight decay of $10^{-4}$, and a global batch size of 1024. Training runs for
1000k optimization steps on 16 GPUs using bfloat16 mixed precision. The loss
weights for 3D keypoints, 2D keypoints, global orientation, articulated hand
pose, and shape are $0.05$, $0.01$, $0.001$, $0.001$, and $0.0005$,
respectively. Scale, translation, and color augmentation follow the
WiLoR settings. In-plane
rotation augmentation is disabled because rotating the crop without applying
the identical transformation to the full-image intrinsics and box token would
break camera consistency. Horizontal flipping is also disabled.
Following~\cite{si2026anyhand}, each batch is sampled from the original WiLoR training mixture and
HandVista with probabilities $0.6$ and $0.4$, respectively. 

\section{Additional Qualitative Comparisons on In-the-Wild Data}

As shown in~\cref{fig:in_the_wild}, we qualitatively compare our model with WiLoR and AnyHand on the in-the-wild EPIC-KITCHENS~\cite{damen2020epic} dataset. Our model demonstrates clear advantages in challenging scenarios involving extreme egocentric viewpoints, truncation at image boundaries, and hand–object occlusions. In these cases, both WiLoR and AnyHand exhibit noticeable reconstruction errors, whereas our model produces substantially more accurate reconstructions. These results highlight the improved generalization enabled by the diverse synthetic samples in HandVista.

\section{Limitations}
\label{sec:appendix_limitations}

\paragraph{Coverage of long-tail hand poses.}
The pose distribution of HandVista is derived from annotated poses in
existing datasets and samples produced by generative hand-pose models. Although
we aggregate as many complementary pose sources as practical, their combined
support cannot cover every articulation encountered in unconstrained images.
Rare gestures, unusual viewpoints, extreme self-occlusion, and task-specific
hand configurations may therefore remain underrepresented. A promising future
direction is to expand the pose space using long-tail examples mined from
in-the-wild images and videos. Such examples could be reconstructed, verified,
and incorporated into the rendering-and-generation pipeline while preserving
the same geometry-aware quality-control requirements.

\end{document}